\documentclass[letterpaper, 10 pt, conference]{ieeeconf}

\IEEEoverridecommandlockouts

\centerfigcaptionsfalse

\usepackage{amsmath}
\usepackage{amssymb}
\usepackage{algorithm}
\usepackage{algorithmic}

\usepackage{graphicx}
\usepackage{xcolor}

\usepackage{adjustbox}
\usepackage{multirow}
\usepackage{makecell}
\usepackage{xspace}

\usepackage{cite}
\usepackage[colorlinks=true,allcolors=blue,bookmarks=true]{hyperref}
\usepackage[nameinlink,capitalize]{cleveref}
\crefname{figure}{Fig.}{Figs.}
\Crefname{figure}{Fig.}{Figs.}
\usepackage{bbm}
\usepackage{setspace}

\newcommand{\methodname}{VON-LIO\xspace}

\newcommand{\R}{\mathbb{R}}
\newcommand{\Sph}{\mathbb{S}}

\newcommand{\vect}[1]{\mathbf{#1}}

\newcommand{\pt}{\vect{p}}
\newcommand{\axis}{\vect{a}}
\newcommand{\normal}{\vect{n}}
\newcommand{\sign}{s}
\newcommand{\vis}[1]{\text{vis}(#1)}
\newcommand{\kn}{k_{n}}
\newcommand{\kr}{k_{r}}
\newcommand{\viewpt}{\vect{v}}

\newcommand{\planarity}{\rho}
\newcommand{\signprob}{P_{s}}
\newcommand{\planaritythr}{\tau_{\rho}}
\newcommand{\signprobthr}{\tau_{s}}
\newcommand{\reliable}{\gamma}
\newcommand{\axisstd}{\sigma_{a}}
\newcommand{\tiltstd}{\sigma_{\varepsilon}}

\newcommand{\phat}{\hat{\pt}}

\newcommand{\cloud}{\mathcal{P}}
\newcommand{\cloudhat}{\hat{\cloud}}

\newcommand{\fastlio}{FAST-LIO2\xspace}
\newcommand{\fasterlio}{Faster-LIO\xspace}

\newcommand{\lidar}{LiDAR\xspace}
\newcommand{\imu}{IMU\xspace}

\newcommand{\neighborshat}{\widehat{\mathcal{N}}}

\title{\LARGE \bf

\methodname: Uncertainty-Aware Viewpoint-Oriented Normals for Indoor LiDAR-Inertial Odometry Under Structural Occlusion}

\hypersetup{pdftitle={VON-LIO: Uncertainty-Aware Viewpoint-Oriented Normals for Indoor LiDAR-Inertial Odometry Under Structural Occlusion}, pdfauthor={Jeongsang Ryu, Hangyo Cho, Cheolhyeon Kwon}}
\author{Jeongsang Ryu, Hangyo Cho, and Cheolhyeon Kwon$^{*}$%
\thanks{This work has been submitted to the IEEE for possible publication. Copyright may be transferred without notice, after which this version may no longer be accessible.}%
\thanks{The authors are with the Department of Mechanical Engineering, Ulsan National Institute of Science and Technology, Ulsan 44919, South Korea (e-mail: {\tt\small ryujs@unist.ac.kr; hgcho@unist.ac.kr; kwonc@unist.ac.kr}).}%
\thanks{$^{*}$Corresponding author: Cheolhyeon Kwon.}%
}

\begin{document}

\maketitle
\thispagestyle{empty}
\pagestyle{empty}

\begin{abstract}
Indoor environments often contain thin structures, such as walls and floor slabs, whose two faces are close together but face opposite directions.
When a scan is registered to the map in such structures, a scan point can be matched to a map point on the occluded face.
As such matches accumulate over scans, the two faces merge into one in the map and the odometry accuracy degrades.
Viewpoint-oriented normals can reject these erroneous matches, but they are not always reliable, since noisy points and grazing views make their direction uncertain.
This letter presents \methodname{}, a \lidar{}-inertial odometry framework that quantifies this uncertainty in two steps, first for the tilt of the plane fitted to neighboring points and then for the side of this plane that faces the viewpoint.
Accordingly, only reliable normals reject matches to the occluded face, while the map keeps the normals of both faces separately and refines them with later scans.
Experiments on two public benchmark datasets show that \methodname{} is more accurate than the baseline methods in most environments.
In particular, the resulting map keeps the two faces of each slab apart in a stairwell, where the absolute trajectory error is 43\% below that of the best baseline.
\end{abstract}

 \section{INTRODUCTION}

\begin{figure}[t]
\centering
\includegraphics{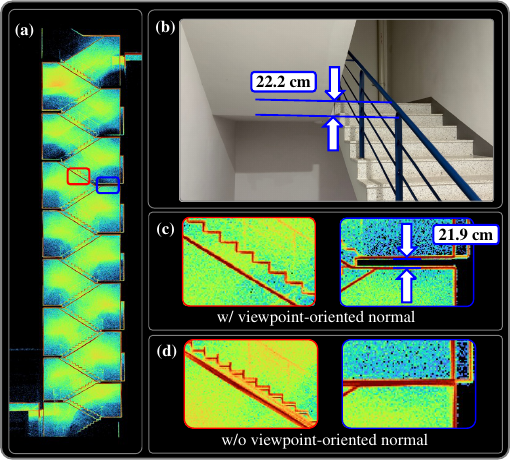}\caption{Mapping of an eight-story stairwell, recorded with a handheld device carrying a Livox MID360 and its built-in IMU.
    (a) shows the mapping result across all floors, with a staircase boxed in red and an inter-floor slab in blue.
    (b) is a photograph of the slab, whose two faces lie 22.2\,cm apart, measured on site.
    (c) and (d) enlarge the two regions, framed in the same colors, in the maps built by \methodname{}, which uses viewpoint-oriented normals according to their uncertainty, and by \fastlio{}, which does not use them, respectively.
    In \methodname{}, the two faces remain 21.9\,cm apart in the map. In \fastlio{}, the slab collapses into a single surface and the staircase blurs.}
\label{fig:concept}
\end{figure}

\lidar{} odometry and mapping methods have been widely adopted in autonomous mobile systems~\cite{zhang2014loam,xu2022fast,vizzo2023kiss}, as they rely on direct range measurements that are unaffected by lighting conditions.
However, their accuracy can degrade in indoor environments with thin structures such as walls, doors, and inter-floor slabs.
During scan-to-map registration, most of these methods form correspondences by pairing each scan point with its nearest map points in Euclidean distance.
Near a thin structure, these nearest points can lie on the opposite, occluded face and thus yield wrong correspondences.
Over successive scans, these wrong correspondences eventually collapse the two oppositely oriented faces into a single plane, a failure known as the double-side issue~\cite{zhou2021lidar} (see \Cref{fig:concept}).

Existing methods~\cite{zhou2021lidar,huang2023log,chung2024nv,zhao2025ii} address the double-side issue with viewpoint-oriented surface normals, which reject correspondences to the occluded face.
Such a normal is estimated by fitting a plane to neighboring points measured from a single viewpoint, taking the line perpendicular to this plane as its axis, and then choosing the sign that orients this axis toward the side of the plane facing that viewpoint.
However, the axis can easily become uncertain, since the neighboring points can be sparse, noisy, or non-planar, and this uncertainty propagates into the sign.
An erroneous surface normal can thus discard valid correspondences or admit wrong ones, yet the uncertainty of such normals remains underexplored, as existing measures assess only that of the axis~\cite{pauly2002efficient,weinmann2015semantic,nguyen2023slict,pathak2009revisiting,yuan2022efficient}.

To account for this uncertainty, we propose \methodname, a \lidar-inertial odometry (LIO) framework that quantifies the uncertainty of each viewpoint-oriented normal and uses it in both the correspondence search and the map update.
Following the two-step estimation of the normal, we first assess the axis by the planarity of the neighboring points and quantify its angular uncertainty from the number and spread of these points.
We then derive the probability that the sign is correct from the angular uncertainty of the axis and the viewing angle, since under a grazing view, where the line of sight runs nearly parallel to the surface, even a small axis error can reverse the sign.
Finally, a normal is deemed reliable only if both the planarity of its neighboring points and the probability that its sign is correct pass their respective thresholds.

The quantified uncertainty of each normal then governs how it is used in the two components.
First, the correspondence search excludes a map point whose normal faces away from the current viewpoint, but only when that normal is reliable.
Second, the map update keeps normals of dissimilar directions together in a voxel and refines each with a reliable normal of a similar direction, but only when the new normal has a smaller axis uncertainty.
Through both components, \methodname{} keeps a thin structure from collapsing into a single plane.
The main contributions of this letter are as follows:

\begin{itemize}
    \item We quantify the uncertainty of each viewpoint-oriented normal for both its axis and sign estimates, so that a normal is used only if both are reliable.
\item We use the quantified uncertainty to exclude map points whose reliable normals face away from the viewpoint in the correspondence search and to refine several normals per voxel in the map update.
    \item We evaluate \methodname{} on two public benchmark datasets, where it achieves the lowest absolute trajectory error in most environments and keeps the two faces of each slab apart.
\end{itemize}

 \section{Related Work}
\label{sec:related}

\subsection{Unoriented Normals for \lidar{} Odometry}

Surface normals have long served as a fundamental geometric cue in \lidar{} odometry.
LOAM~\cite{zhang2014loam} established an early feature-based framework that selects edge and planar features by local surface smoothness.
Later systems extended this framework, exploiting the ground plane in a two-step optimization~\cite{shan2018lego} or fusing \imu{} preintegration, \lidar{} odometry, and loop closure in a factor graph~\cite{shan2020lio}.
Without explicit feature extraction, \fastlio{}~\cite{xu2022fast} fits a local plane to the nearest map points during registration, maintaining the map in an ikd-tree~\cite{cai2021ikd} for incremental updates.
Building on \fastlio{}, later work speeds up the neighbor search with hashed incremental voxels~\cite{bai2022faster} or updates the state at each point instead of each frame~\cite{he2023point}.

Whether from explicit feature extraction or from plane fitting at registration, the estimated surface normals form the point-to-plane residual~\cite{low2004linear,rusinkiewicz2001efficient}, which is especially effective in indoor environments dominated by planar structures.
Moreover, the distribution of these normals is exploited to address \lidar{} degeneracy, either by selecting the points that best constrain each direction of motion~\cite{deschaud2018imls} or by detecting geometrically under-constrained directions~\cite{tuna2023x}.
However, since both the residual and the degeneracy handling depend only on the axis of each normal, its sign is never determined, and the double-side issue~\cite{zhou2021lidar} remains unresolved.

\subsection{Viewpoint-Oriented Normals for \lidar{} Odometry}

With a viewpoint-oriented normal, a correspondence with an occluded map point can be identified during scan-to-map registration.
A consistency check compares the scan and map normals~\cite{zhou2021lidar,behley2018efficient,huang2023log,chung2024nv,zhao2025ii}, and a visibility check tests whether a map normal faces the viewpoint~\cite{behley2018efficient,huang2023log}.
Either can be applied after the correspondence search as outlier rejection, as in LOG-LIO~\cite{huang2023log} and NV-LIOM~\cite{chung2024nv}, or inside the search, so that only valid pairs are returned, as in II-NVM~\cite{zhao2025ii}.
However, a consistency check compounds the uncertainty of the scan and map normals, with the further burden of estimating the scan normals before state estimation.

To lighten the burden of normal estimation, several works accelerate it by exploiting the grid-like structure of a spinning \lidar{} scan, projecting the scan into a range image and taking the neighboring points from adjacent pixels.
The normal is then computed from a cross product of neighboring coordinates~\cite{behley2018efficient}, a fast approximate least-squares solution over range values with a precomputed lookup table~\cite{huang2023log,badino2011fast}, or the gradient of the image along azimuth and elevation~\cite{chung2024nv}.
These methods aim at speed and leave the uncertainty of each normal unquantified.
Several measures assess the uncertainty of a normal estimated from neighboring points, either by the planarity of these points~\cite{pauly2002efficient,weinmann2015semantic,nguyen2023slict} or by propagating the covariance of the points to the plane~\cite{pathak2009revisiting,yuan2022efficient}.
However, both address only the axis of the normal, not how its uncertainty affects the sign.

Apart from their use in the correspondence search, the normals must also be stored efficiently in the map and updated as new scans arrive.
Some maps store planes, each given by a normal and its distance from the origin~\cite{zhou2021lidar}, or surfels, small surface disks~\cite{behley2018efficient}. Newly estimated planes or surfels are then either associated with existing ones or added to the map.
More commonly, points with a normal attached to each are stored in submaps~\cite{chung2024nv} or in a single global map~\cite{huang2023log,zhao2025ii}, since existing point-map tools such as voxel downsampling and incremental insertion carry over directly.
Some of these maps go further and organize the points by voxel, deriving a surfel once its points form a plane~\cite{huang2023log} or recording the normals of both the front and back faces~\cite{zhao2025ii}.
However, these point-based maps merely accumulate every incoming normal with equal weight, regardless of its uncertainty.

\begin{figure*}[t]
\centering
\includegraphics{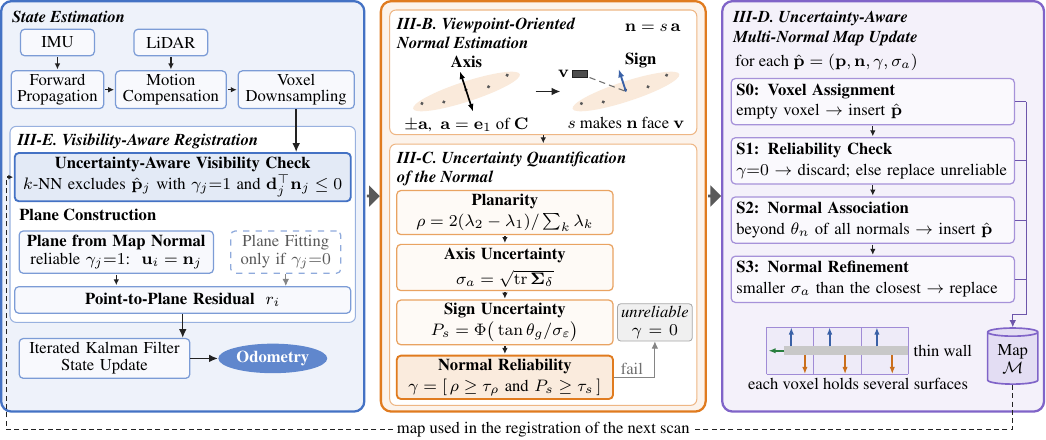}\caption{Overall architecture of \methodname{}. The viewpoint-oriented normal and its uncertainty are estimated after the state estimation. Both then govern the map update and the registration of the next scan.}\label{fig:overview}
\end{figure*}

 \section{Method}
\label{sec:method}

\subsection{System Overview}
\label{subsec:overview}

LIO systems comprise two essential parts, state estimation and map update.
The former determines the sensor pose from the acquired \lidar{} and \imu{} measurements, and the latter manages the map, keeping only points that are not spatially redundant. Between these two parts, \methodname{} estimates a viewpoint-oriented normal at each downsampled point (\Cref{subsec:normal_estimation}) and quantifies its uncertainty (\Cref{subsec:uncertainty}), as illustrated in \Cref{fig:overview}. The map update then stores several normals per voxel and refines each of them according to its uncertainty (\Cref{subsec:map_update}). The stored normals are used in the registration of the next scan, in which a $k$-nearest neighbor ($k$-NN) search excludes map points whose reliable normal faces away. Then, a reliable map normal that faces the viewpoint, together with its position, defines the plane of the point-to-plane residual (\Cref{subsec:registration}).

 \subsection{Viewpoint-Oriented Normal Estimation}
\label{subsec:normal_estimation}
A viewpoint-oriented normal $\normal \in \Sph^2$ is estimated in two steps, first its axis and then its sign, which are combined as \begin{equation}
\normal = \sign\,\axis,
\nonumber
\end{equation}
with the unoriented normal $\axis$ giving the axis and the sign $\sign \in \{+1,-1\}$ its direction.
To keep the cost low, a normal is estimated only at the points downsampled for state estimation. In contrast, the neighboring points of these points are drawn from the motion-compensated scan before downsampling, so that they sample the surface densely.
Specifically, for each downsampled point $\pt_q$, the neighboring points $\mathcal{N}$ are the $\kn$ points nearest to $\pt_q$, and the axis is obtained from their sample covariance $\vect{C} \in \R^{3\times3}$~\cite{hoppe1992surface}, given by \begin{equation}
\vect{C} = \frac{1}{|\mathcal{N}|}\sum_{\pt \in \mathcal{N}}(\pt - \bar{\pt})(\pt - \bar{\pt})^\top,
\label{eq:sample_covariance}
\end{equation}
where $\bar{\pt}$ is their mean.
With the eigenvalues $\lambda_1 \le \lambda_2 \le \lambda_3$ of $\vect{C}$ and their eigenvectors $\vect{e}_1$, $\vect{e}_2$, and $\vect{e}_3$, the axis is the eigenvector of the smallest eigenvalue, $\axis = \vect{e}_1$, which is perpendicular to the plane that best fits $\mathcal{N}$.
However, the axis alone leaves the sign undetermined, since $\pm\axis$ are both eigenvectors of $\lambda_1$.
The sign is therefore chosen to orient the axis toward the viewpoint $\viewpt$, the position of the sensor, as \begin{equation}
\sign =
\begin{cases}
+1, & \axis^\top (\viewpt - \pt_q) \ge 0, \\
-1, & \text{otherwise}.
\end{cases}
\label{eq:sign}
\end{equation}

 \subsection{Uncertainty Quantification of the Normal}\label{subsec:uncertainty}
The axis fitted to the neighboring points can be wrong for two reasons.
First, the neighboring points may not come from a single plane, as around edges, corners, or clutter, in which case the eigenvector of the smallest eigenvalue does not represent a surface at all.
Second, even on a single plane, sensor noise and surface roughness perturb the sample covariance of \eqref{eq:sample_covariance}, so that the estimated axis deviates from the true axis.
In what follows, we first distinguish plane-like neighboring points by their planarity, then analyze how noise perturbs their axis and how this error can reverse the sign.

\subsubsection{Planarity}
To keep only plane-like neighboring points, we use the planarity~\cite{nguyen2023slict,huang2023log}, expressed as \begin{equation}
\planarity = \frac{2(\lambda_2 - \lambda_1)}{\lambda_1 + \lambda_2 + \lambda_3},
\label{eq:planarity}
\end{equation}
which lies in $[0,1]$ and reaches its maximum when $\lambda_1 = 0$ and $\lambda_2 = \lambda_3$, meaning that the neighboring points lie exactly on a plane and spread isotropically within it. Only neighboring points whose planarity passes the threshold $\planaritythr$ are treated as a plane, excluding edges, corners, and clutter.

\subsubsection{Axis Uncertainty}
For plane-like neighboring points whose planarity passes $\planaritythr$, the error of the estimated axis $\axis$ can be expressed, to first order, as a tilt, $\axis_\text{true} \approx \axis + \delta_2\vect{e}_2 + \delta_3\vect{e}_3$, where $\delta_2$ and $\delta_3$ are its components toward the other two eigenvectors $\vect{e}_2$ and $\vect{e}_3$. It is assumed that the noise of the neighboring points along the normal is independent and identically distributed (i.i.d.) Gaussian. According to the principal component analysis of Gaussian points~\cite{anderson1963asymptotic}, the tilt $\boldsymbol{\delta} = (\delta_2, \delta_3)$ is asymptotically a zero-mean Gaussian, $\boldsymbol{\delta} \sim \mathcal{N}(\vect{0}, \boldsymbol{\Sigma}_\delta)$, whose covariance is given by \begin{equation}
\boldsymbol{\Sigma}_\delta = \mathrm{diag}\!\left(\frac{\lambda_1\lambda_2}{|\mathcal{N}|\,(\lambda_2-\lambda_1)^2},\ \frac{\lambda_1\lambda_3}{|\mathcal{N}|\,(\lambda_3-\lambda_1)^2}\right),
\label{eq:axis_covariance}
\end{equation}
where the two entries are the variances of the tilts toward $\vect{e}_2$ and $\vect{e}_3$.
Notably, these variances depend on the ratios $\lambda_1/\lambda_2$ and $\lambda_1/\lambda_3$ and on $|\mathcal{N}|$.

\begin{figure}[t]\centering
\includegraphics{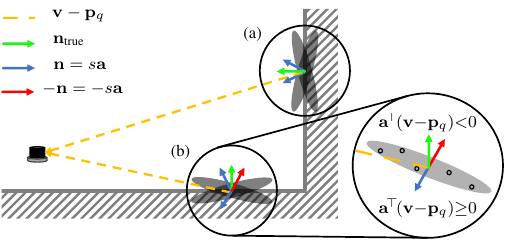}\caption{Sign uncertainty of a viewpoint-oriented normal under a grazing view. The shaded ellipses show the same uncertainty of the axis in (a) and (b).
    In (a), a small tilt of the axis keeps the normal $\normal$ selected by \eqref{eq:sign} close to the true normal. In (b), under a more grazing view, the same tilt can leave $\normal$ farther from the true normal than $-\normal$ is.} \label{fig:sign_uncertainty}
\end{figure}
\subsubsection{Sign Uncertainty}
The sign in \eqref{eq:sign} is determined by the inner product of the axis and the line of sight, so the axis uncertainty propagates through this product to the sign. When this inner product is close to zero, even a small axis error can reverse the sign, which geometrically means that the sign becomes more uncertain as the view becomes more grazing relative to the axis error, as illustrated in \Cref{fig:sign_uncertainty}.

\begin{figure}[t]
\centering
\includegraphics{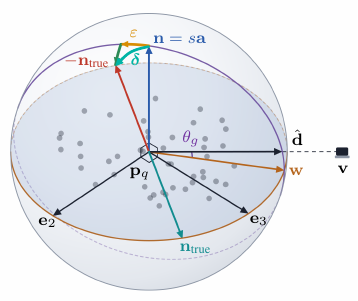}\caption{Geometric analysis of the sign uncertainty. The true axis is tilted from the estimated axis by $\boldsymbol{\delta}$, whose component along $\vect{w}$ tilts $\sign\axis$ by the angle $\varepsilon$ away from the line of sight, with $\vect{w}$ the unit projection of the line of sight $\hat{\vect{d}}$ onto the plane of $\vect{e}_2$ and $\vect{e}_3$.
    When $\varepsilon > \theta_g$ as drawn, $\sign\axis$ lies near $-\vect{n}_\text{true}$, opposite to the true normal.}
\label{fig:axis_error}
\end{figure}

To quantify this uncertainty, we analyze the geometric relation between the grazing angle and the axis error, as illustrated in \Cref{fig:axis_error}. Specifically, the unit line of sight $\hat{\vect{d}} = (\viewpt - \pt_q)/\|\viewpt - \pt_q\|$ meets the plane of $\vect{e}_2$ and $\vect{e}_3$ at the grazing angle
\begin{equation}
    \theta_g = \arcsin\left|\axis^\top\hat{\vect{d}}\right| \;\in\; \left[0,\ \tfrac{\pi}{2}\right].
\label{eq:grazing_angle}
\end{equation}
For the axis error, the true axis deviates from the estimated axis by the tilt $\boldsymbol{\delta}$ of \eqref{eq:axis_covariance} in any direction within the plane. However, only the component of $\boldsymbol{\delta}$ along $\vect{w} = (w_2, w_3)$, i.e., the unit projection of $\hat{\vect{d}}$ onto the plane, can reverse the sign, since the remaining component rotates the axis about $\hat{\vect{d}}$ and leaves $\axis^\top\hat{\vect{d}}$ unchanged. The component along $\vect{w}$ tilts $\sign\axis$ by the angle $\varepsilon$ with $\tan\varepsilon = -\sign\,\vect{w}^\top\boldsymbol{\delta}$, whose value is positive when the tilt is away from the line of sight. Accordingly, the standard deviation of $\tan\varepsilon$ is ${\tiltstd = \sqrt{\vect{w}^\top \boldsymbol{\Sigma}_\delta\, \vect{w}}}$.

Measured on the plane of $\normal$ and $\vect{w}$, in which $\hat{\vect{d}}$ also lies, the angle between $\hat{\vect{d}}$ and the true axis taken with the estimated sign $\sign$ is $90^\circ - \theta_g + \varepsilon$. Therefore, the sign is correct if and only if this axis faces the viewpoint, i.e., $90^\circ - \theta_g + \varepsilon < 90^\circ$, or equivalently $\varepsilon < \theta_g$, and the probability that it is correct is \begin{equation}
\signprob = P\!\left(\tan\varepsilon < \tan\theta_g\right) = \Phi\!\left(\frac{\tan\theta_g}{\tiltstd}\right),
\label{eq:sign_probability}
\end{equation}
where $P(\cdot)$ denotes the probability of an event and $\Phi: \R \rightarrow [0,1]$ is the standard normal cumulative distribution function. Since a negative $\varepsilon$ tilts the axis toward the line of sight and can never reverse the sign, the probability in \eqref{eq:sign_probability} is one-sided. As a result, $\signprob$ falls to the probability of a coin flip as $\theta_g$ vanishes.

\subsubsection{Normal Reliability}
\label{subsubsec:normal_reliability}

An estimated viewpoint-oriented normal is reliable only if both its axis and sign estimates are reliable. For the axis, the planarity of \eqref{eq:planarity} suffices, since it rejects neighboring points that are not plane-like, which the axis uncertainty alone cannot detect, and also bounds that uncertainty from above. For the sign, the probability of \eqref{eq:sign_probability} accounts for the axis uncertainty under the current view. The reliability is therefore checked by the following binary indicator \begin{equation}
\reliable =
\begin{cases}
1, & \planarity \ge \planaritythr \text{ and } \signprob \ge \signprobthr, \\
0, & \text{otherwise}.
\end{cases}
\label{eq:reliability}
\end{equation}

 \subsection{Uncertainty-Aware Multi-Normal Map Update}
\label{subsec:map_update}

Upon the normal estimation, each point is regarded as a candidate for the map update. However, the candidates are selectively used for this update, since most of them are spatially redundant. Unlike maps that fix the number of surfaces per voxel to one surfel~\cite{huang2023log} or to a front and a back face~\cite{zhao2025ii}, \methodname{} allows a voxel to hold several surfaces, each defined by a viewpoint-oriented normal for an available direction. The resulting map can contain rich normal information without a finer voxel size, and each normal is refined by replacing it with one of smaller axis uncertainty.

The map of \methodname{} is built as an ikd-tree~\cite{cai2021ikd}, in which each candidate point $\pt$ is augmented with $\normal$, $\reliable$, and $\axisstd$, where $\axisstd = \sqrt{\mathrm{tr}\,\boldsymbol{\Sigma}_\delta}$ quantifies the tilt $\boldsymbol{\delta}$ of \eqref{eq:axis_covariance}. Then, each augmented candidate point and the set of all candidates in a scan are respectively denoted by $\phat = (\pt, \normal, \reliable, \axisstd)$ and $\cloudhat$. Accordingly, each voxel $V_j$ holds a set $\{\phat_j^{(m)}\}_{m=1}^{M_j}$ of $M_j$ augmented points, one per direction, and is updated through the following four stages (\Cref{alg:map_update}).

\textbf{Stage 0: Voxel Assignment.}
As in standard voxel-based maps, $\phat$ is assigned to the voxel $V_j$ that encloses $\pt$, and is stored directly if $V_j$ is empty. Stages 1--3 apply when $V_j$ already holds points.

\textbf{Stage 1: Reliability Check.}
Given a nonempty voxel $V_j$, this stage discards an unreliable candidate with $\reliable = 0$ in \eqref{eq:reliability}. A reliable candidate with $\reliable = 1$ directly replaces the unreliable point that Stage 0 may have stored in $V_j$, and proceeds to Stage 2 otherwise.

\textbf{Stage 2: Normal Association.}
Given reliable points in $V_j$, a candidate $\phat$ that reaches this stage is redundant in position $\pt$. This stage checks whether the normal $\normal$ of $\phat$ still adds a new direction to $V_j$.
To this end, the normal is compared with those stored in $V_j$ and associated with the one closest in direction, whose index is \begin{equation}
m^* = \underset{m \in \{1,\dots,M_j\}}{\arg\max}\ \normal^\top \normal_j^{(m)}.
\label{eq:normal_association}
\end{equation}
If the two normals differ by at least the angular threshold $\theta_n$, i.e., $\normal^\top \normal_j^{(m^*)} \le \cos\theta_n$, they represent different surfaces, and $\phat$ is added to the voxel.
Thus, a voxel holds one point for each direction that $\theta_n$ separates.

\begin{figure}[t]
\centering
\includegraphics{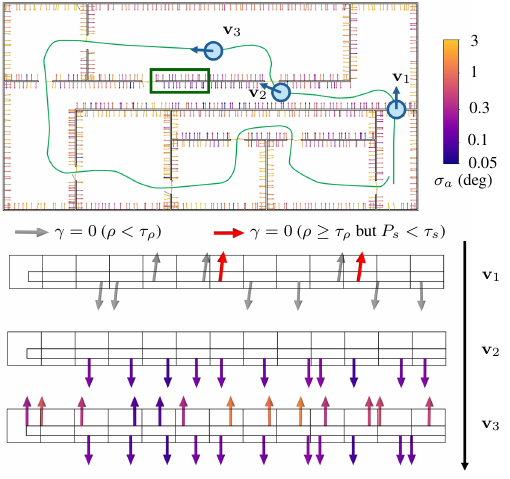}\caption{Uncertainty-aware multi-normal map update in an indoor Gazebo simulation, where rooms are separated by walls 10\,cm thick and scanned with a 32-channel spinning \lidar{} model.
    The top panel shows the final map colored by the axis uncertainty $\axisstd$, together with the sensor path.
    The bottom panels magnify the wall boxed in green when the sensor is at $\viewpt_1$--$\viewpt_3$. Under the grazing view at $\viewpt_1$, every normal is unreliable. The gray ones fail the planarity condition, whereas the red ones, whose sign is wrong, fail only the condition on $\signprob$. These normals are replaced by the first reliable ones at $\viewpt_2$ (Stage~1), which are in turn replaced by those of smaller $\axisstd$ (Stage~3), and the normals of the other face are added at $\viewpt_3$ (Stage~2).}
\label{fig:map_update}
\end{figure}

\textbf{Stage 3: Normal Refinement.}
Given a normal in $V_j$ within $\theta_n$ of $\normal$, a candidate $\phat$ that reaches this stage is redundant in both position $\pt$ and direction $\normal$. To refine the map, the candidate replaces the point $\phat_j^{(m^*)}$ associated by \eqref{eq:normal_association} when its axis uncertainty $\axisstd$ is smaller than $\sigma_{a,j}^{(m^*)}$, and is discarded otherwise.
Each surface is thus represented by its normal estimate with the smallest axis uncertainty over all scans so far, not by its first estimate, as exemplified in \Cref{fig:map_update}.

\begin{algorithm}[t]
\caption{Uncertainty-Aware Multi-Normal Map Update}
\label{alg:map_update}
\begin{spacing}{1.0}
\begin{algorithmic}[1]
\REQUIRE Candidate point set $\cloudhat$, voxel map $\mathcal{M}$
\ENSURE Angular threshold $\theta_n$
\FOR{each $\phat = (\pt,\; \normal,\; \reliable,\; \axisstd) \in \cloudhat$}
    \STATE $V_j \leftarrow \text{GetVoxel}(\mathcal{M},\; \pt)$;\; $M_j \leftarrow |V_j|$ \COMMENT{Stage 0}
    \IF{$M_j = 0$}
        \STATE Insert $\phat$
    \ELSIF[Stage 1]{$\reliable = 1$}
        \IF{$\reliable_j^{(1)} = 0$}
            \STATE Delete $\phat_j^{(1)}$;\; Insert $\phat$
        \ELSE
            \STATE $m^* \leftarrow \arg\max_{m}\, \normal^\top \normal_j^{(m)}$ \COMMENT{Stage 2}
            \IF{$\normal^\top \normal_j^{(m^*)} \le \cos\theta_n$}
                \STATE Insert $\phat$
            \ELSIF[Stage 3]{$\axisstd < \sigma_{a,j}^{(m^*)}$}
                \STATE Delete $\phat_j^{(m^*)}$;\; Insert $\phat$
            \ENDIF
        \ENDIF
    \ENDIF
\ENDFOR
\end{algorithmic}
\end{spacing}
\end{algorithm}

 \subsection{Visibility-Aware Registration}

\label{subsec:registration}

The scan-to-map registration of \methodname{} is built on that of \fastlio{}~\cite{xu2022fast}, in which the correspondence search pairs each scan point $\pt_i^L$ with its $\kr$ nearest map points $\neighborshat_i$ by a $k$-NN search. Then, a local plane $\vect{u}_i^\top\vect{x} + b_i = 0$ with unit normal $\vect{u}_i$ is fitted to $\neighborshat_i$, and the point-to-plane residual is given by
\begin{equation}
r_i = \vect{u}_i^\top (\vect{R}\pt_i^L + \vect{t}) + b_i ,
\label{eq:point_to_plane}
\end{equation}
where $(\vect{R}, \vect{t})$ is the \lidar{} pose to be estimated in the world frame. If $\neighborshat_i$ were gathered by Euclidean distance alone, it would include neighbors invisible from the current viewpoint, and the plane fitted to them would deviate from the visible surface.

To exclude such neighbors without the computational burden of estimating scan normals for a consistency check, we embed a visibility check in the $k$-NN search.
Here, unlike in existing visibility checks~\cite{huang2023log,behley2018efficient}, each map point $\phat_j$ examined by the search is assigned one of three visibility states, given by
\begin{equation}
\vis{\phat_j} =
\begin{cases}
\textit{undefined}, & \reliable_j = 0, \\
\textit{visible},   & \reliable_j = 1,\ \vect{d}_j^\top \normal_j > 0, \\
\textit{invisible}, & \reliable_j = 1,\ \vect{d}_j^\top \normal_j \le 0,
\end{cases}
\label{eq:visibility}
\end{equation}
where $\vect{d}_j = \viewpt - \pt_j$ is the line of sight from the map point to the viewpoint, and $\viewpt = \vect{t}$ is the current estimate of the sensor position in the world frame.
The search excludes only the map points that \eqref{eq:visibility} classifies as \textit{invisible}, since excluding those of undefined visibility as well would leave many scan points without a correspondence where few normals are reliable. This exclusion takes place while the ikd-tree is searched, so that up to $\kr$ accepted neighbors are returned. As a trade-off, an occluded point whose visibility is undefined can still be accepted, but such a point is replaced as soon as a later scan provides a reliable normal for its voxel.

The plane of \eqref{eq:point_to_plane} can instead be given by a reliable map normal and its position, without plane fitting.
Specifically, when the nearest accepted neighbor $\phat_j \in \neighborshat_i$ is reliable with $\reliable_j = 1$, its stored normal and position define the plane as $\vect{u}_i = \normal_j$ and $b_i = -\normal_j^\top \pt_j$, so that \eqref{eq:point_to_plane} becomes
\begin{equation}
r_i = \normal_j^\top \big( \vect{R}\pt_i^L + \vect{t} - \pt_j \big).
\label{eq:map_normal_residual}
\end{equation}
Otherwise, $(\vect{u}_i, b_i)$ is fitted to $\neighborshat_i$ by least squares. The resulting residuals are then used in the iterated Kalman filter, in which the state update and the correspondence search are repeated over its iterations.

\begin{table}[t]
\centering
\caption{Parameters of \methodname, fixed across all sequences.}
\label{tab:parameters}
\footnotesize
\setlength{\tabcolsep}{4pt}
\begin{tabular}{c l c}
\hline
 & Parameter & Value \\
\hline
\makecell{Normal\\estimation}
 & number of neighbors, $\kn$              & 30 \\
\hline
\multirow{2}{*}{Reliability} & planarity threshold, $\planaritythr$ & 0.8 \\
& probability threshold, $\signprobthr$   & $\Phi(2) \approx 0.977$ \\
\hline
\multirow{2}{*}{\makecell{Map\\update}}
 & voxel size                              & 0.35\,m \\
 & angular threshold, $\theta_n$            & $60^\circ$ \\
\hline
\multirow{2}{*}{Registration}
 & number of neighbors, $\kr$              & 5 \\
 & filter iterations                       & 3 \\
\hline
\end{tabular}
\end{table}

 \section{Experimental Results}
\label{sec:experiments}

\begin{figure*}[t]
\centering
\includegraphics[trim=0 4 0 0,clip]{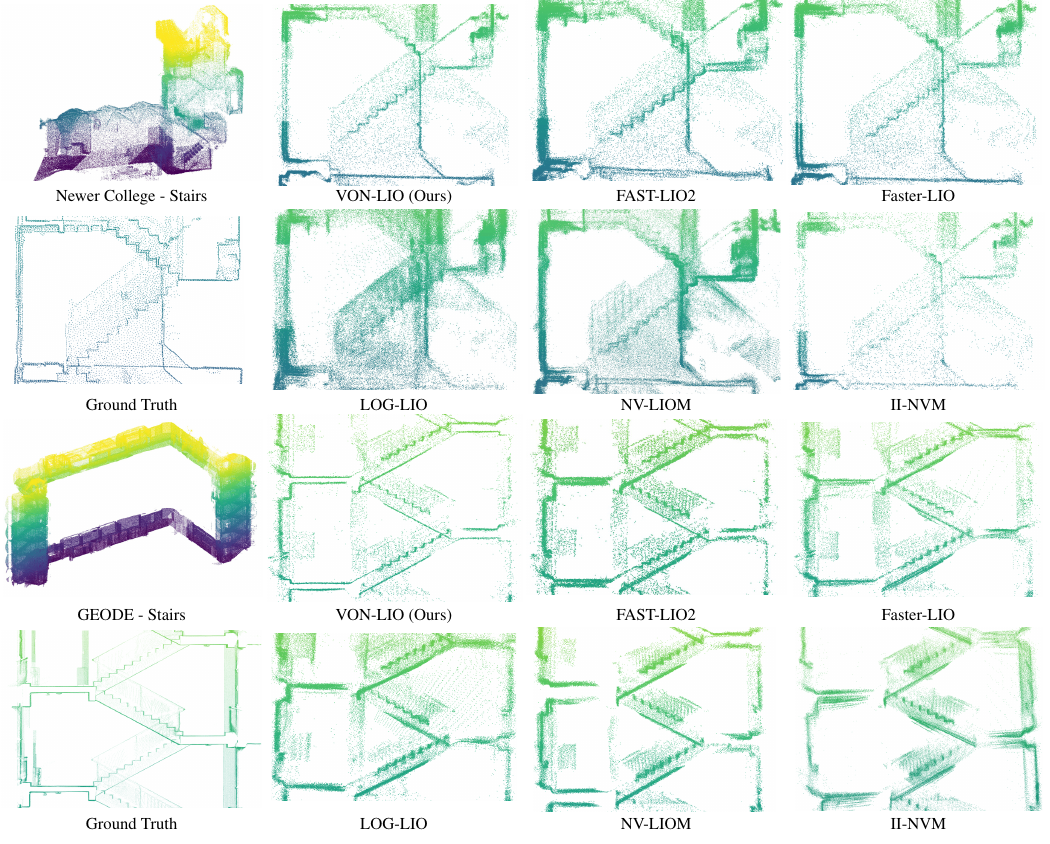}

\caption{Accumulated point cloud maps of the Newer College (top) and GEODE (bottom) Stairs sequences, with the same region cropped from the map of each method. The panels labeled with the dataset--sequence names show the whole mapping results of \methodname{}, colored by height.
    In GEODE, \methodname{} keeps the two faces of each slab apart, but \fastlio{} and \fasterlio{} draw them closer together.}
\label{fig:map_comparison}
\end{figure*}

\subsection{Benchmark Test Setup}
\label{subsec:setup}
\begin{table}[t]\centering
\caption{ATE (m)~$\downarrow$ on the Newer College and GEODE datasets.}
\label{tab:ate}
\fontsize{8}{9.5}\selectfont \setlength{\tabcolsep}{2pt}
\renewcommand{\arraystretch}{1.0}
\begin{tabular}{c l|ccccc|c}
\hline
 & Sequence & \makecell{FAST-\\LIO2~\cite{xu2022fast}} & \makecell{Faster-\\LIO~\cite{bai2022faster}} & \makecell{LOG-\\LIO~\cite{huang2023log}} & \makecell{NV-\\LIOM~\cite{chung2024nv}} & \makecell{II-\\NVM~\cite{zhao2025ii}} & \makecell{VON-\\LIO} \\
\hline
\multirow{12}{*}{\rotatebox{90}{Newer College}} & Quad E & \textbf{0.0689} & 0.0764 & 0.0995 & 0.3578 & 0.4924 & \underline{0.0692} \\
 & Quad M & \underline{0.0584} & 0.0811 & 0.0737 & 0.1834 & 0.7708 & \textbf{0.0580} \\
 & Quad H & \underline{0.0589} & 0.1976 & 0.1113 & 0.2524 & 0.5808 & \textbf{0.0562} \\
 & Stairs & 0.1253 & \underline{0.0794} & 0.1246 & 0.1335 & \textbf{0.0625} & 0.1238 \\
 & Cloister & \underline{0.0619} & 0.3177 & 0.5970 & 0.1854 & 0.3549 & \textbf{0.0617} \\
 & Math E & \textbf{0.0925} & 0.1142 & 0.1199 & 0.1316 & 0.2675 & \underline{0.0940} \\
 & Math M & \textbf{0.1046} & 0.1634 & 0.1364 & 0.1738 & 0.6729 & \underline{0.1059} \\
 & Math H & \underline{0.0591} & 0.1407 & 0.0794 & 0.2953 & 5.4045 & \textbf{0.0544} \\
 & Under E & \textbf{0.0291} & 0.0332 & 0.0442 & 0.1124 & 0.1675 & \underline{0.0302} \\
 & Under M & \underline{0.0328} & 0.0351 & 0.0617 & 0.1134 & 0.2598 & \textbf{0.0320} \\
 & Under H & \underline{0.0489} & 0.0518 & 0.0548 & 0.1841 & 0.4018 & \textbf{0.0468} \\
 & Park & \underline{0.3007} & 0.3103 & 0.4950 & 2.0158 & 4.8304 & \textbf{0.2825} \\
\hline
\multirow{5}{*}{\rotatebox{90}{GEODE}} & Stairs & \underline{0.1905} & 0.3583 & 0.5961 & 2.3372 & 1.6429 & \textbf{0.1081} \\
 & Offroad 4 & \underline{0.1883} & 0.2341 & 0.3061 & div. & div. & \textbf{0.1768} \\
 & Offroad 5 & \underline{0.2091} & 0.2322 & 0.3804 & div. & div. & \textbf{0.1981} \\
 & Tunnel 2 & \underline{0.3479} & 0.3496 & 0.3545 & div. & 0.3487 & \textbf{0.3464} \\
 & Tunnel 3 & \underline{0.3556} & 0.3589 & 0.3784 & 0.5830 & 0.3867 & \textbf{0.3526} \\
\hline
\end{tabular}
\par\vspace{1mm}
{\footnotesize E, M, and H denote the easy, medium, and hard sequences. div.: diverged. Best in bold, second best underlined.}
\end{table}
 \methodname{} is evaluated on a total of seventeen sequences from two public benchmark datasets.
Twelve sequences, with motions graded from easy to hard, are selected from the Newer College dataset~\cite{zhang2021newercollegeext}, recorded with an Ouster OS0-128 around college buildings and in an underground mine.
Five more sequences are taken from the GEODE dataset~\cite{chen2026heterogeneous}, recorded with an \mbox{OS1-64} in a stairwell, metro tunnels, and off-road terrain.

The baselines are two standard LIO methods, \fastlio{}~\cite{xu2022fast} and \fasterlio{}~\cite{bai2022faster}, together with three methods that use viewpoint-oriented normals, LOG-LIO~\cite{huang2023log}, NV-LIOM~\cite{chung2024nv}, and II-NVM~\cite{zhao2025ii}.
Only sequences recorded with a spinning \lidar{} are selected, since LOG-LIO requires the ring structure of such a \lidar{} to estimate normals.
The downsampling voxel size and map resolution are fixed at 0.35\,m for every method, and the loop closure and pose-graph correction of NV-LIOM are disabled, for a fair comparison of pure odometry.
All results are obtained on an AMD Ryzen 9 7950X, and \methodname{} is run with the parameters of \Cref{tab:parameters} on every sequence.

 \subsection{Comparative Study}
\label{subsec:odometry}
\subsubsection{Odometry}

\Cref{tab:ate} reports the root-mean-square absolute trajectory error (ATE) of the position on all seventeen sequences. The ATE is computed after aligning each whole trajectory in SE(3) to the ground truth~\cite{zhang2021newercollegeext,chen2026heterogeneous} by the method of Umeyama~\cite{umeyama1991least}.
\methodname{} attains the lowest error on twelve sequences and stays within 6.1\,cm of the lowest error on the other five.
The largest gain appears in the GEODE stairwell, where thin slabs are stacked between flights and the error of \methodname{} is 43\% below that of \fastlio{}, the best baseline.
On most other sequences, the gains are small, since the double-side issue rarely arises there.
Notably, the other methods that orient their normals vary widely in accuracy across the sequences. For example, II-NVM attains the lowest error in the Newer College stairwell but reaches 5.40\,m on Math~H, LOG-LIO exceeds the lowest error by 0.54\,m on Cloister, and both II-NVM and NV-LIOM diverge on Offroad~4 and Offroad~5.
This reveals that the accuracy depends not on orienting the normals alone but on how they are used and stored in the map.

 \subsubsection{Mapping}
\label{subsec:mapping}
\Cref{fig:map_comparison} compares the maps of the two stairwells, accumulated from the scans registered by each method, with the ground truth maps captured by a terrestrial laser scanner.
In the Newer College stairwell, II-NVM and \fasterlio{}, which attain the two lowest ATEs, draw the walls and steps sharply and keep the two faces of each slab apart, as does \methodname{}.
By contrast, \fastlio{} blurs them although its ATE is close to that of \methodname{}, and so do LOG-LIO and NV-LIOM.
In the GEODE stairwell, the map of \methodname{} is the closest to the ground truth map.
\fastlio{} and \fasterlio{}, which use no oriented normals, draw the two faces of each slab close together. NV-LIOM keeps them apart despite an ATE that exceeds those of \fastlio{} and \fasterlio{} by more than 1\,m.
Lastly, LOG-LIO and II-NVM do not separate the two faces at all.

 \subsection{Ablation Study}
\label{subsec:ablation}
\begin{table}[t]
\centering
\caption{Ablation variants of \methodname{} and their ATE (m)~$\downarrow$.}
\label{tab:variants}\label{tab:ablation}\footnotesize
\setlength{\tabcolsep}{3.1pt}\begin{tabular}{l l | c c c c c}
\hline
 & Sec. & \methodname{} & A1 & A2 & A3 & A4 \\
\hline
Normal reliability & \ref{subsec:uncertainty} & $\checkmark$ & $\times$ & $\checkmark$ & $\checkmark$ & $\checkmark$ \\
Normal refinement & \ref{subsec:map_update} & $\checkmark$ & $\times$ & $\times$ & $\checkmark$ & $\checkmark$ \\
Multi-normal voxel & \ref{subsec:map_update} & $\checkmark$ & $\checkmark$ & $\times$ & $\checkmark$ & $\checkmark$ \\
Visibility check & \ref{subsec:registration} & $\checkmark$ & $\checkmark$ & $\checkmark$ & $\times$ & $\checkmark$ \\
Exclude undefined & \ref{subsec:registration} & $\times$ & $\times$ & $\times$ & $\times$ & $\checkmark$ \\
\hline\hline
\multicolumn{2}{l|}{GEODE Stairs} & 0.1081 & 0.2520 & 0.2695 & 0.1795 & 2.4792 \\
\multicolumn{2}{l|}{GEODE Offroad~4} & 0.1768 & 0.1837 & 0.1817 & 0.1771 & div. \\
\hline
\end{tabular}
\end{table}

To further examine the efficacy of the individual components of \methodname{}, we evaluate the ablation variants of \Cref{tab:variants} on two contrasting GEODE sequences, namely Stairs, where thin slabs and steps occlude one another, and Offroad~4, an open terrain with few occluding structures.
First, A1 removes the uncertainty quantification and treats every normal equally, without the reliability check.
Second, A2 removes the uncertainty-aware map update, so that the normals are no longer refined and each voxel holds a single normal.
Third, A3 removes the visibility check.
Finally, A4 changes how the visibility check treats the undefined neighbors, excluding them together with the invisible ones.

In Stairs, A1 and A2 increase the error more than twofold.
This increase is predictable, since A1 uses unreliable normals as if they were reliable and A2 keeps only the first normal of each voxel, neither replacing an unreliable normal nor adding a normal of the opposite face.
By contrast, in Offroad~4, neither changes the error by more than 4\%.
In the map of \methodname{} on this sequence, only 30 voxels hold more than one normal, against 1,939 in Stairs, so the removed components have little effect there.
A3 raises the error by 66\% in Stairs, less than A1 and A2, and changes it by only 0.2\% in Offroad~4, which has few occluding structures.
This highlights that the double-side issue is resolved not by the visibility check alone but together with the uncertainty quantification and the uncertainty-aware map update.

\begin{figure}[t]\centering
\includegraphics{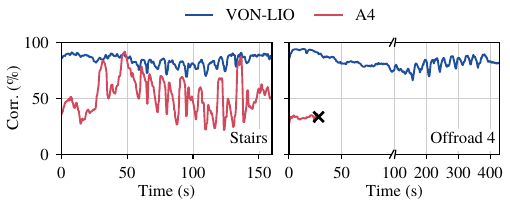}\caption{Ratio of correspondences to the scan points used in the registration of \methodname{} and A4.
    In Stairs, the ratio of A4 fluctuates between about 20\% and 90\%, and in Offroad~4, A4 diverges at 28\,s.}
\label{fig:correspondence_ratio}
\end{figure}

A4 degrades the most in both sequences.
Its error grows from 0.108\,m to 2.479\,m in Stairs, and it diverges in Offroad~4.
Such a degradation stems from a low ratio of correspondences to the scan points, as illustrated in \Cref{fig:correspondence_ratio}.
A4 uses only the neighbors classified as visible by \eqref{eq:visibility}, and thus many scan points do not find enough neighbors to form a correspondence.
In Stairs, the ratio of A4 fluctuates widely around 60\% of that of \methodname{}, whereas in Offroad~4, where few normals are reliable, the ratio stays at only about 35\% and the registration eventually diverges.

\subsection{Processing Time Evaluation} \label{subsec:runtime}
\begin{table}[t]
\centering
\caption{Mean processing time per scan (ms) on the Newer College Stairs sequence.}
\label{tab:runtime}
\footnotesize
\setlength{\tabcolsep}{3pt}
{\begin{tabular}{c|ccccc|c}
\hline
 & \makecell{FAST-\\LIO2} & \makecell{Faster-\\LIO} & \makecell{LOG-\\LIO} & \makecell{NV-\\LIOM} & \makecell{II-\\NVM} & \makecell{VON-\\LIO} \\
\hline
State estimation & 4.19 & 4.30 & 9.42 & 31.40 & 34.79 & 3.93 \\
Normal estimation & -- & -- & 5.83 & 15.82 & 23.88 & 1.74 \\
Map update & 0.09 & 0.06 & 0.54 & 0.01 & 0.53 & 0.23 \\
\hline
Total & 4.29 & 4.35 & 15.79 & 47.22 & 59.21 & 5.89 \\
\hline
\end{tabular}}
\end{table}
\Cref{tab:runtime} reports the computational cost of each method, evaluated in terms of the mean processing time per scan on the Newer College Stairs sequence, recorded with the dense 128-channel OS0-128.
\methodname{} processes a scan in 5.89\,ms, well within the period of a 10-Hz \lidar{}, and only 1.6\,ms slower than FAST-LIO2, the fastest method.
Its normal estimation takes 1.74\,ms, against 5.83 to 23.88\,ms in the other methods that estimate normals.
This is because their normal estimation occurs at the points of each incoming scan before the downsampling, while \methodname{} estimates a normal only at the points downsampled for state estimation.
Moreover, \methodname{} estimates the normals after the state estimation, so that the odometry output is not delayed.

 \section{CONCLUSION}

This letter has presented \methodname{}, a \lidar{}-inertial odometry framework that quantifies the uncertainty of the viewpoint-oriented normal for indoor environments with thin structures.
Through the proposed uncertainty quantification, only reliable normals govern the correspondence search and the map update, which refines each surface with the normal of the smallest axis uncertainty.
On two public benchmark datasets, \methodname{} attained the lowest absolute trajectory error in twelve of the seventeen sequences, and in a stairwell with stacked thin slabs, its map kept the two faces of each slab most clearly apart.
Despite this accuracy in practice, the axis uncertainty in \methodname{} assumes i.i.d. Gaussian noise along the normal. Future work will take into account practical uncertainty factors, such as the range- and angle-dependent noise of the sensor, to make the normal estimate more reliable.

 \bibliographystyle{ieeetr}
\bibliography{ref}

\end{document}